\documentclass[preprint,12pt,numbers,nopreprintline]{elsarticle}
\usepackage{lmodern}
\usepackage{amsmath,amssymb,amsthm,booktabs,microtype}
\usepackage{algorithm,algorithmic}
\usepackage[hidelinks]{hyperref}
\usepackage[capitalize,noabbrev]{cleveref}
\biboptions{sort&compress}
\newtheorem{theorem}{Theorem}

\newcommand{\E}{\mathbb E}
\newcommand{\Prob}{\mathbb P}
\newcommand{\opt}{C^\star}
\newcommand{\hg}{\mathrm{HG}}
\newcommand{\Var}{\operatorname{Var}}
\newcommand{\prn}{C_{\mathrm{PRN}}}
\newcommand{\lb}{L_{\mathrm{A}}}

\journal{Neurocomputing}
\hypersetup{pdfauthor={Haifeng Sun and Guojun Li},pdftitle={Sharing Random Ranks for Label-efficient Evaluation of Neural Networks}}
\begin{document}
\begin{frontmatter}
\title{Sharing Random Ranks for Label-efficient Evaluation of Neural Networks}
\author[zpc]{Haifeng Sun\corref{cor}}
\ead{sunhaifeng@zjjcxy.cn}
\author[zpc]{Guojun Li}
\ead{liguojun@zjjcxy.cn}
\cortext[cor]{Corresponding author.}
\affiliation[zpc]{organization={Zhejiang Police College},city={Hangzhou},country={China}}
\begin{abstract}
Two classifiers can place the same image in different confidence bins. If each bin requires a uniform sample of a prescribed size, how many labels can the evaluations share? We prove that assigning a common random rank to records that never compete in a bin cannot increase any record's probability of requiring a label. For two partitions with equally sized bins, bipartite matching minimizes expected label cost for arbitrary quotas. We quantify the cost of requiring independent bins. For crossing partitions with equal bin sizes and a common non-census quota, every design achieving full reuse increases aggregate error variance for some label assignments. Across 270 neural evaluation configurations, matching reduced expected label cost by 10.48\% on average relative to a shared random ordering. Requiring independent bins for one model rules out at least 71.83\% of the available savings on average. On 10,000 Fashion-MNIST images, savings ranged from 2.29\% to 14.30\% for confidence bins and from 0.48\% to 1.37\% for predicted classes. These results separate the benefits for bin reporting from the precision of overall model comparisons.
\end{abstract}
\begin{keyword}
Neural network evaluation \sep Confidence binning \sep Label efficiency \sep Sample coordination \sep Finite population sampling
\end{keyword}
\end{frontmatter}

\section{Introduction}
A team evaluating two image classifiers may ask how often each one is wrong among its least confident predictions. To examine the full confidence range, the team could divide the test collection into bins for each model and request a simple random sample from each bin. The reference class of one image resolves both predictions, even when the models disagree. The models generally assign the image to different bins. Drawing each sample separately can therefore waste labels.

\begin{figure}[htbp]
\centering
\includegraphics[width=.71\linewidth]{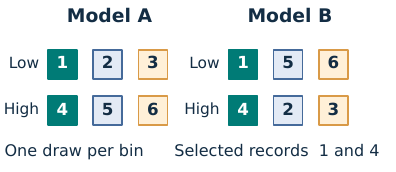}
\caption{Two partitions of six records. The columns within each model identify the three priority classes. The first priority wins in this example, so both models use records 1 and 4. Each bin selects each of its records with probability $1/3$.}
\label{fig:example}
\end{figure}

A standard way to encourage reuse assigns each image a permanent random number (PRN) and takes the lowest numbers within every bin \citep{ernst}. This approach coordinates decisions about the same image. We also coordinate the \emph{competitors} that determine whether it enters a sample. Consider the example in \cref{fig:example}. With one draw per bin, independent samples require $10/3$ distinct labels on average. PRN requires $2.60$. Giving one shared priority to records 1 and 4, a second to 2 and 5, and a third to 3 and 6 reduces the cost to exactly two. Each bin still sees three independent priorities.

This distinction matters for neural evaluation. Confidence can be miscalibrated \citep{guo}, so estimating a bin's empirical error rate still requires labels. Equal-mass bins occur in calibration studies \citep{roelofs}. They also provide a setting in which sample coordination has an exact solution for two models. A uniform reference sample per bin supports existing finite-population procedures, regardless of the accuracy of the score used to form that bin. It does not imply that the different reports are independent.

\paragraph{Main contributions}
We study how many labels two evaluations can share, what independence costs, and how the resulting dependence affects statistical precision. We make four contributions.

\begin{enumerate}
\item \textbf{Optimal sharing for two models.} We prove that merging ranks of records that never compete preserves the entire uniform sample law in every bin and cannot increase any record's inclusion probability in the union. We characterize when a rank assignment attains the cost lower bound. When all bins in both partitions have the same size, bipartite matching attains this bound for arbitrary quotas (\cref{sec:merge}).
\item \textbf{The price of independence.} We bound the extra labels needed to keep one model's bins independent and give the exact cost for one draw per bin. For a fixed number of bins with nontrivial limiting overlap and a common sampling fraction in $(0,1)$, independence rules out at least $1/\sqrt{2}$ of the savings over PRN in the limit (\cref{sec:ind}).
\item \textbf{Precision under label reuse.} We derive a common quota rule that minimizes the variance of each bin mean under an expected budget. For crossing partitions with equally sized bins and a common non-census quota, every design achieving full reuse increases aggregate variance for some outcomes (\cref{sec:variance}).
\item \textbf{Evidence across evaluation tasks.} On archived episodes and handwritten digits, matching saves 10.48\% on average over PRN across 270 configurations. On 10,000 Fashion-MNIST images, savings reach 14.30\% for confidence bins and 1.37\% for predicted classes. We also quantify the uncertainty of the paired error difference (\cref{sec:exp}).
\end{enumerate}

\section{Related work}
\subsection{Efficient evaluation of predictive models}
Active testing and active model comparison use informative acquisition probabilities to estimate risk or risk differences \citep{kossen,sawade}. Stratification and allocation can improve accuracy estimation in computer vision and neural network testing \citep{fogliato,wu}. For multiple classifiers, one can select informative examples to identify a strong model \citep{okanovic} or estimate joint label and score distributions from partially labeled data \citep{ssme}.

Our objective is to deliver a specified set of reports for \emph{both} models. The evaluator has already specified each sample size and its full marginal law. Only the dependence between samples remains free. This constraint is appropriate when separate groups use established reporting procedures. It excludes designs that change acquisition within a bin to prioritize uncertain examples.

In model-assisted sampling, auxiliary predictions can also reduce variance through a correction based on sampled residuals \citep{sarndal}. Stratified prediction-powered inference similarly combines human responses with auxiliary predictions in model evaluation \citep{stratppi}. We examine residual correction separately from the choice of records. In particular, the average of several bin estimates can have a different variance under two designs even when every constituent estimate has exactly the same law.

\subsection{Overlap and coupling}
Matei and Skinner \citep{matei} coordinate samples with given inclusion probabilities using controlled selection. Schiopu-Kratina et al.\ \citep{schiopu} maximize conditional overlap in repeated stratified surveys. Maximizing overlap is equivalent to minimizing the union for two fixed-size samples. With three samples, a record used in all three yields three pairwise agreements but saves two labels. We count each reference once. Classical designs can require independent sampling across strata within a survey. Our main construction allows dependence between bins of the same model. We quantify the cost of reinstating independence in \cref{sec:ind}.

Coordinated bottom-$k$ sketches share ranks by item to support queries over multiple sets \citep{cohen}. Our procedure uses the known family of slices to identify distinct records that may share a rank. A later query containing both records could invalidate the design. For one draw per slice, minimizing the expected number of distinct outcomes gives the minimal coupling problem of Makur and Singh \citep[Theorem~4]{makur}. Their max-Doeblin bound is attainable if the second-largest probabilities of each outcome across rows sum to at most one. For two partitions with $t$ bins of equal size, this sum is $t$. Their later criterion for four marginals \citep[author version, Theorem~3]{leak} covers the case $t=2$ with one draw per bin. Our matching construction attains the bound for arbitrary $t$ and extends to larger quotas, where two distinct samples can overlap partially. Hardness results for other multimarginal transport costs \citep{mmot} do not directly establish hardness for the union cost with uniform fixed-size marginals.

\section{Sampling requirements and estimands}\label{sec:model}
A fixed evaluation collection has records $i\in[N]$ with unknown reference values $Y_i$. There are $m$ nonempty slices $A_j$ with sizes $N_j$ and integer quotas $1\le q_j\le N_j$. Prediction scores, bin boundaries, tie rules and quotas are frozen before drawing the samples. We condition on these inputs and the reference values. Our guarantees average over sampling. We introduce a separate working model only to study a proxy for variance.

One reference can determine several losses $y_{ji}=\ell_j(i,Y_i)$. For example, different classifiers can have different error indicators for one image. Two distinct executions of the same task remain distinct records unless one reference truly resolves both. For every $s\subseteq A_j$ of size $q_j$, an admissible design must satisfy
\begin{equation}
 \Prob(S_j=s)=\binom{N_j}{q_j}^{-1}.
 \label{eq:law}
\end{equation}
The quantity of interest is
\begin{equation}
 \opt=\min_{\text{admissible laws}}\E |U|,\qquad U=\bigcup_{j=1}^m S_j .
 \label{eq:objective}
\end{equation}
Thus a duplicate label request costs nothing after the first one. A budget on expectation generally permits overspending on a particular draw. Stopping early when the union is large can violate \cref{eq:law}.

\paragraph{Why the entire law matters}
A rule that picks the first or last pair of four records with equal probability gives the right marginal inclusion probabilities. If only the first pair fails, the chance of seeing no failures is $1/2$, compared with $1/6$ for a uniform pair. Thus first-order inclusion probabilities alone cannot preserve a confidence procedure based on the observed count.

For binary losses, let $K_j=\sum_{i\in A_j}y_{ji}$ and $D_j=\sum_{i\in S_j}y_{ji}$. Under \cref{eq:law}, $D_j\sim\hg(N_j,K_j,q_j)$, the hypergeometric count from $q_j$ draws without replacement. In particular, $D_j/q_j$ is unbiased. For a fixed threshold $\epsilon_j\in[0,1)$, set $k_j=\lfloor N_j\epsilon_j\rfloor+1$. To certify a rate at most $\epsilon_j$, use the lower-tail probability
\begin{equation}
 P^{\rm test}_j=\Prob\{\hg(N_j,k_j,q_j)\le D_j\}.
 \label{eq:test}
\end{equation}
Certifying only when $P^{\rm test}_j\le\alpha/m$ controls the chance of any false certification at $\alpha$, as in multiple-testing approaches to risk control \citep{ltt}. Indeed, turning an unmarked item into a marked one cannot decrease its count in a common subset. Thus the largest rejection probability under $K_j\ge k_j$ occurs at $k_j$, where the discrete $p$-value is super-uniform. Apply the union bound. The expected number of true certifications at fixed quotas is also invariant by linearity. Joint probabilities and the precision of pooled estimates need separate analysis.

\section{Sharing ranks across records}
\label{sec:merge}
Write $J(i)=\{j:i\in A_j\}$ and drop uncovered records. Define $p_j=q_j/N_j$. We call a slice a row of the membership matrix. Every admissible design incurs cost at least
\begin{equation}
 L_0=\sum_i p_i^\star,\qquad p_i^\star=\max_{j\in J(i)}p_j .
 \label{eq:inclusion}
\end{equation}
Indeed the event that a label is needed includes its selection by any single audit. For prices $w_i\ge0$, weight each summand by $w_i$.

\subsection{A monotone operation}
A coloring $c$ is legal if every slice contains distinct colors. Equivalently, join records occurring together in any slice by an edge and properly color the resulting graph. Give each color an independent uniform priority $U_c$ on $(0,1)$. In each row $j$ take the $q_j$ smallest priorities. The case of one color per record is PRN. A merge identifies two colors that never occur together in a slice, giving the combined class a single independent uniform priority.

\begin{theorem}[Per-record dominance]\label{thm:merge}
Every legal coloring satisfies \cref{eq:law}. Any legal merge weakly decreases $\Prob(i\in\bigcup_j S_j)$ for every record $i$. Hence every legal coloring costs at most PRN in expectation, simultaneously for all nonnegative prices.
\end{theorem}
\begin{proof}
The priorities within any slice are independent and continuous, so their order is uniform. Consider merging red and blue. If $i$ is red, none of its rows contains blue. The joint law on those rows is unchanged. The same holds for blue.

Otherwise condition on $U_{c(i)}=u$ and all priorities except red and blue. In each row containing $i$, at most one competitor is unresolved. The event that $i$ wins a place is constant, or it is exactly $U_{\rm red}>u$ or $U_{\rm blue}>u$. The last two alternatives arise when exactly $q_j-1$ fixed competitors precede $i$. The union probability changes only if both alternatives occur and no row guarantees selection. In that case it drops from $1-u^2$ to $1-u$, a gain of $u(1-u)$. Integrating proves the claim. Starting from singleton colors, any legal coloring can be obtained by successive legal merges.
\end{proof}

This proof identifies where to look for savings. Merging competitors helps a record only when two of its rows can simultaneously be at the selection threshold. In particular, records occurring in just one row cannot benefit individually. The theorem compares expectations. A particular draw need not get cheaper, and two incomparable colorings need not be ordered by the number of colors.

\begin{algorithm}[htbp]
\caption{Greedy rank sharing for arbitrary slices}
\label{alg:rank}
\begin{algorithmic}[1]
\STATE Set $W_{jk}=|A_j\cap A_k|$. Start with no colors.
\FOR{record $i$ in decreasing order of $|J(i)|$}
\STATE Find colors $c$ with $T_c\cap J(i)=\varnothing$, where $T_c$ collects rows already using $c$.
\IF{there is an available color}
\STATE Choose one maximizing $\sum_{j\in J(i),\,k\in T_c} W_{jk}$.
\ELSE
\STATE Create a color $c$ with $T_c=\varnothing$.
\ENDIF
\STATE Set $c(i)=c$ and $T_c\gets T_c\cup J(i)$.
\ENDFOR
\STATE Draw one fresh priority per color and take the lowest $q_j$ priorities in each row.
\end{algorithmic}
\end{algorithm}

\paragraph{A general implementation}
\Cref{alg:rank} favors merges that align competitors for many shared records. Its score counts opportunities, ignoring the unknown probability of simultaneous thresholds. Break item ties by ledger order and color ties by creation order. First-fit omits the score and uses the first available color. The guarantee is the same for both. With $h$ final colors and $I=\sum_j N_j$, a dense implementation can build $W$ in $O(Nm^2)$ time and scan all colors in $O(Nhm)$ additional time by summing the relevant rows of $W$ once per record. Incidence lists need $O(m^2+hm+I)$ space, while our reference implementation reserves $O(m^2+Nm)$ space for dense arrays. Subsequent draws require $h$ uniforms and $O(I)$ expected time using linear selection on precomputed row indices. The reference sampler also validates the input by sorting each row of colors before a call. The coloring requires no reference labels from the evaluation set.

\subsection{Certifying optimality}
Let $C_j$ be the set of colors of row $j$. For each $i$, fix a row $a\in J(i)$ attaining $p_i^\star$. Put $R_j=C_j\setminus\{c(i)\}$ for $j\in J(i)$.

\begin{theorem}[Containment criterion]\label{thm:cert}
A legal coloring attains $L_0$ if and only if for every $i$ and $j\in J(i)$,
\begin{equation}
 |R_a\setminus R_j|+\min\{q_j-1,|R_a\cap R_j|\}<q_a.
 \label{eq:cert}
\end{equation}
\end{theorem}
\begin{proof}
Equality in \cref{eq:inclusion} requires every selection of $i$ to imply its selection by $a$ almost surely. If $i$ is selected by $j$, at most $q_j-1$ colors of $R_j$ can precede it. The left side of \cref{eq:cert} is the largest possible number of preceding colors in $R_a$. Put all colors unique to $R_a$ first, then as many common colors as allowed, followed by $c(i)$ and the remainder. Such orders have positive probability, proving necessity as well as sufficiency.
\end{proof}

If all rows have size $k$ and a common quota $q<k$, this reduces to equality of color sets whenever rows overlap. Indeed any differing color sets permit $q$ competitors from one row, including a color missing from the other, to precede $i$. Thus a legal coloring attains the bound exactly when it uses $k$ colors per connected component. More generally, a common color set works for \emph{arbitrary} quotas, since each row takes a prefix of the same random order.

\subsection{Two partitions from different predictors}
Suppose each record belongs to exactly one bin of predictor A and one of predictor B. Make a bipartite multigraph on bins, with a distinct edge for each record joining its two bins. An edge color is a rank class. The regular case below uses the matching decomposition behind K\H{o}nig's line coloring theorem.

\begin{theorem}[Matched partitions]\label{thm:match}
If both partitions have $t$ bins of size $k$, one can attain $L_0$ in polynomial time for all quotas. At common quota $q$ the cost is exactly $tq$ on every draw.

Suppose instead that each side has $t$ bins with sizes in $\{k,k-1\}$ for $k\ge 2$. If the subgraph induced by size-$k$ bins has a perfect matching, the expected cost equals $L_0$ for quotas $q_j=\lceil f N_j\rceil$ with a common $0<f\le1$.
\end{theorem}
\begin{proof}
In the regular case, every set of $s$ left bins has at least $s$ neighbors by counting its $ks$ edges. Hall's theorem \citep[Chapter~1]{lovasz} gives a perfect matching. Remove it, assign it one color, and repeat. Every bin sees every color. For a common quota each of the $q$ winning colors contributes exactly $t$ records.

In the second case first give the matching of large bins color $k$. The remaining graph is $(k-1)$-regular and receives colors $1,\ldots,k-1$. For an edge joining unequal bins the larger bin has one extra competitor. If quotas agree, winning there implies winning in the smaller bin. If its quota is one higher, winning in the smaller bin implies winning in the larger. These exhaust the cases. The events are nested, so their union probability equals the larger marginal.
\end{proof}

Given the two bin indices of each record, the decomposition takes $O(kt^3+N)$ time with dense assignments. Our code additionally constructs the intersection table from two dense indicator matrices in $O(Nt^2)$ time and validates the coloring by sorting each row. When the condition fails, pair missing degrees across sides with dummy edges, decompose the resulting regular graph and discard dummy edges before drawing ranks. This always gives a legal coloring. \Cref{eq:cert} still tests for equality. The sufficient condition on large bins is substantive. The matrix of intersection sizes
$\left(\begin{smallmatrix}0&1&1\\1&0&0\\1&0&0\end{smallmatrix}\right)$ has degrees $(2,1,1)$ on each side, and the two large bins have no connecting record.

\section{The cost of independent bins}\label{sec:ind}
Let $A_1,\ldots,A_t$ and $B_1,\ldots,B_t$ be two partitions with common bin size $k$ and common quota $q$. Denote their intersection sizes by $d_{jl}=|A_j\cap B_l|$. A PRN design samples disjoint bins independently within each partition. The matching design generally does not. We first impose independence only on the samples drawn for model A. Let $\opt_{\rm A}$ denote the resulting constrained minimum.

\begin{theorem}[Price of independence]\label{thm:price}
For each fixed $l$ let $M_l$ be distributed as the sum of independent variables $X_{jl}\sim\hg(k,d_{jl},q)$ over $j$. Then
\begin{equation}
 \opt_{\rm A}\ \ge\ \lb:=tq+\frac12\sum_{l=1}^{t}\E|M_l-q|.
 \label{eq:price}
\end{equation}
For $0<q<k$ this exceeds $tq$ whenever a bin of B crosses a boundary of A. For $q=1$ the bound is attainable and
\begin{equation}
 \opt_{\rm A}=t+\sum_l\prod_j(1-d_{jl}/k).
 \label{eq:one}
\end{equation}
\end{theorem}
\begin{proof}
The first partition uses exactly $tq$ labels. In $B_l$ the number already covered has the stated distribution because the A samples are independent. The B sample needs at least $(q-M_l)_+$ new labels. These contributions are disjoint across $l$. Since $\E M_l=q$, their expected sum gives \cref{eq:price}. A nontrivial intersection contributes positive variance when the quota is interior, giving strictness.

At quota one, take any already sampled record from each nonempty $B_l$, for example from the first represented A bin. Write $a_i$ for the unconditional probability that this step takes record $i\in B_l$. We have $a_i\le 1/k$ because only A selections are eligible. The deficits $1/k-a_i$ sum to $\Prob(M_l=0)$. On the empty event draw from $B_l$ proportionally to these deficits, omitting the step for null events. Every record then has probability $1/k$. This attains the deficit bound simultaneously for all $l$, proving \cref{eq:one}.
\end{proof}

If both partitions require independent bins, $\max\{\lb,L_{\rm B}\}$ is a lower bound, with $L_{\rm B}$ obtained by transposing $d$. The construction at quota one only promises independence within A. For larger quotas, matching the total count alone does not specify how to obtain a uniform subset. \ref{app:transport} gives an exact optimization for the one-sided requirement.

\subsection{How much of the PRN gap does independence explain?}
Let $\prn$ be the expected PRN cost. When $\prn>tq$, the fraction
\begin{equation}
 R_k=\frac{\lb-tq}{\prn-tq}
 \label{eq:share}
\end{equation}
lower bounds the share of the achievable savings over PRN that is lost by requiring independent A bins. The next result gives its limit.

\begin{theorem}[Fixed number of bins]\label{thm:asym}
Fix $t$ and let $k\to\infty$, $q/k\to p\in(0,1)$ and $d_{jl}/k\to w_{jl}$. Suppose at least one column of $w$ has two positive entries. Then
\begin{equation}
 R_k\longrightarrow
 \frac{\sum_l\sqrt{1-\sum_j w_{jl}^2}}
 {\sqrt{2}\sum_{jl} w_{jl}\sqrt{1-w_{jl}}}
 \ \ge\ \frac{1}{\sqrt{2}}.
 \label{eq:limit}
\end{equation}
Uniform intersections $w_{jl}=1/t$ attain the lower endpoint.
\end{theorem}
The proof in \ref{app:limit} compares the fluctuation of the number of already labeled records with the difference between the two PRN thresholds faced by a shared record. The constant is asymptotic. It is not a finite-sample lower bound for arbitrary quotas.

\section{Precision at fixed cost and fixed quota}\label{sec:variance}
\subsection{Reinvesting a common label budget}
Throughout this section each model has $t$ bins of size $k\ge2$. For a common quota $q$, the variance of a bin sample mean is $(1/q-1/k)s_j^2$, where $s_j^2$ is the finite-population variance with denominator $k-1$. A common quota of $q$ costs at least $tq$ in expectation, and matching spends exactly that amount. Thus, with a hard budget $D\in[t,tk]$, matching with $u=\lfloor D/t\rfloor$ attains the largest possible fixed common quota.

If only the mean budget is constrained, choose a common quota $Q\in\{1,\ldots,k\}$. Set $Q=u+1$ with probability $\delta=D/t-u$ and $Q=u$ otherwise, independently of all ranks and outcomes. At $D=tk$ take a census. The bin estimator is unbiased conditional on $Q$, so its variance is $s_j^2(\E[1/Q]-1/k)$. This choice minimizes the variance of each unadjusted bin sample mean among random common quotas with uniform sampling conditional on the quota. Indeed $\E Q\le D/t$ for any such rule, and the piecewise linear interpolation of $1/x$ at positive integers is decreasing and convex. Jensen's inequality gives the claimed minimum. This statement concerns bin means. A discrete test need not have monotone power as its quota grows, as illustrated by \cref{fig:budget-fixed}.

\subsection{What changes for aggregate error?}
Fix an outcome $y_i$ of interest for model A, for example whether its predicted class is incorrect. Average the $t$ sample means of A to estimate the overall error rate. For a matching decomposition $c$, let $z_h(y)$ be the mean of the $t$ outcomes assigned color $h$, and let $s_z^2(y)$ be the variance of these $k$ means with denominator $k-1$. Write $a_q=1/q-1/k$. We have
\begin{equation}
 V_{\rm PRN}=\frac{a_q}{t^2}\sum_{j=1}^t s_j^2,\qquad
 V_{\rm match}=a_q s_z^2(y).
 \label{eq:var}
\end{equation}
The first expression uses independent bin samples. The second follows because matching samples $q$ of the $k$ color means uniformly. The usual sample variance of the selected color means gives an unbiased estimate of $s_z^2(y)$ for $q\ge2$. Jensen's inequality yields $V_{\rm match}\le t V_{\rm PRN}$, with equality for identical nonconstant label sequences by color in all bins.

\begin{theorem}[No uniform variance improvement]\label{thm:variance}
Suppose $0<q<k$ and some $B_l$ intersects more than one bin of A. For every admissible design of expected cost $tq$ there are binary label vectors with aggregate variance above PRN and others with variance below PRN.
\end{theorem}
\begin{proof}
Both partitions use $tq$ labels. Equality of union cost forces their two sets of selected records to coincide almost surely. Fix a crossing bin $B_l$ and write $d_j=d_{jl}$. For any $G\subseteq[t]$, mark records in $B_l$ in the A bins indexed by $G$ and mark records outside $B_l$ in the remaining bins. Set $D_G=\sum_{j\in G}d_j$. The number of sampled marks is
$2H+(t-|G|-1)q$ with $H\sim\hg(k,D_G,q)$, since the shared sample contains exactly $q$ records of $B_l$. The ratio of its variance to that under PRN is
\begin{equation}
 \frac{4D_G(k-D_G)}{\sum_j d_j(k-d_j)}.
 \label{eq:ratio}
\end{equation}
The denominator is positive. Under a uniformly random subset $G$, $\E D_G=k/2$ and $\Var(D_G)=\sum_j d_j^2/4$, so the mean ratio equals one. The empty set yields zero. Some subset must therefore yield a ratio greater than one.
\end{proof}
This obstruction applies even to designs outside the rank family. For a bin crossing exactly two A bins, separating those two indices in $G$ gives ratio two.

\subsection{Selecting a decomposition before labeling}
Let $g_i$ be a network's predicted probability of failure. We use these scores as a proxy for its errors. Among a fixed list of matching decompositions choose the one minimizing $s_z^2(g)$. This uses no held-out labels. Every candidate meets the same quotas at the same cost, and the selection precedes the fresh priority draw. For this calculation alone, model the losses of A as random variables $L_i$. Assume they are uncorrelated conditional on the design inputs with conditional means $g_i$ and variances $\sigma_i^2$. Averaging over this model gives
\begin{equation}
 \E_L s_z^2(L)=s_z^2(g)+\frac{1}{kt^2}\sum_i\sigma_i^2 .
 \label{eq:proxy}
\end{equation}
Indeed each color mean has noise variance $t^{-2}\sum_{i:c(i)=h}\sigma_i^2$, and the expected sample variance adds their average to the signal variance. Only the first term depends on the decomposition. This explains when the proxy is appropriate. Miscalibration and repeated tasks can undermine the working model.

A separate option is the model-assisted difference estimator \citep{sarndal}. Add the known mean of $g$ to the sample estimate of the mean residual $y-g$. It remains design-unbiased for any frozen $g$. Its variance follows \cref{eq:var} with residuals replacing labels. We evaluate both interventions because selecting a partition of the records and changing the estimator can have different effects.

\section{Experiments}\label{sec:exp}
We first compare the cost of evaluating two fitted predictors, then examine independence and precision, and finally test what happens when the groups are unequal or overlap. We replay sampling on collections with known outcomes. Costs are the numbers of distinct reference labels a design would have requested. These are retrospective comparisons, with no new annotation campaign.

\subsection{Data and design}\label{sec:data}
\paragraph{Episode failure}
We use the airline and retail domains of $\tau$-bench \citep{tau}. From the four historical archives at commit \texttt{59a200c6}, we obtain 1,980 completed episodes. Each record is one task execution. Subtracting each archived binary reward from one gives 797 failures. We use counts of assistant, tool and user messages, distinct tool names, total characters in tool messages, and model and domain indicators. Tasks with identifiers divisible by three supply 672 training episodes across both domains. All executions of a given task within a domain stay together. The evaluation sets contain 396 airline and 912 retail episodes. The predictors use completed traces, so the exercise concerns retrospective triage.

\paragraph{Handwritten digits}
We use the 1,797 images of size $8\times8$ in the test split of the UCI digits collection \citep{digits}, distributed with scikit-learn as \href{https://scikit-learn.org/stable/modules/generated/sklearn.datasets.load_digits.html}{\texttt{load\_digits}}. A permutation with seed 5831 assigns 900 to evaluation and 897 to training. Each classifier provides a score of one minus its largest predicted class probability. A single true digit resolves every classifier's loss on that image. We make no inference about new writers.

\paragraph{Predictors}
Model A is a multilayer perceptron (MLP) with 64 hidden units. Model B is either an MLP with hidden widths 64 and 32 or a logistic classifier. Each model standardizes features using only the training set. We fit the MLPs at seeds 11, 29, 47, 71 and 101. For A and the second MLP respectively, mean areas under the ROC curve are 0.654 and 0.585 on airline and 0.626 and 0.594 on retail. Mean digit accuracies are 96.2\% and 95.7\%. These scores provide different orderings of the same evaluation records.

\paragraph{Comparisons}
For each predictor, sort by increasing failure probability or digit uncertainty, preserving input order at ties. Split into $t\in\{4,6,12\}$ consecutive bins and use quota $q=\lceil fk\rceil$ at $f\in\{0.05,0.15,0.30\}$. This gives 90 pairs of partitions and 270 configurations including quotas. We average per-configuration percentages with equal weights. The same records recur across settings. Standard deviations over seeds describe sensitivity to training on a fixed split.

Independent sampling draws each bin separately and caches repeated labels. PRN shares a rank for a given record across all bins. Match uses \cref{thm:match}. All methods receive identical bins and quotas. For these equal bins the independent and matched costs are $N[1-(1-q/k)^2]$ and $tq$. We calculate PRN costs by polynomial integration (\ref{app:replay}). We report $100(1-C_{\rm method}/\prn)$ as percentage savings. Outcomes enter the assessment of variance after the design is fixed.

\subsection{How many labels can the two evaluations share?}
Match attained the lower bound in all 270 configurations. Savings over PRN averaged 10.48\% and ranged from 3.46\% to 24.77\%. Mean savings fell from 15.39\% at the 5\% fraction to 9.58\% at 15\% and 6.47\% at 30\%. At 12 bins and 15\%, the two airline MLPs require 60 labels per draw, compared with 72.19 on average for PRN (\cref{tab:main}). Both models request five labels in every bin. There is no reduction in any bin's sample size.

\begin{table}[htbp]
\centering
\caption{Expected distinct labels for 12 bins per predictor at 15\%. A is always the shallow MLP. The last column reports mean percentage savings over PRN with one sample standard deviation across five training seeds.}
\label{tab:main}
\small
\setlength{\tabcolsep}{4pt}
\begin{tabular}{llrrrr}
\toprule
Data & Model B & Independent & PRN & Match & Savings (\%)\\
\midrule
Airline & MLP      & 110.91 & 72.19 & 60 & $16.88\pm0.12$\\
        & Logistic & 110.91 & 71.37 & 60 & $15.93\pm0.28$\\
Retail  & MLP      & 265.26 & 163.79 & 144 & $12.08\pm0.07$\\
        & Logistic & 265.26 & 162.57 & 144 & $11.42\pm0.15$\\
Digits  & MLP      & 264.96 & 162.58 & 144 & $11.43\pm0.14$\\
        & Logistic & 264.96 & 162.45 & 144 & $11.36\pm0.06$\\
\bottomrule
\end{tabular}
\end{table}

\begin{figure}[htbp]
\centering
\includegraphics[width=.98\linewidth]{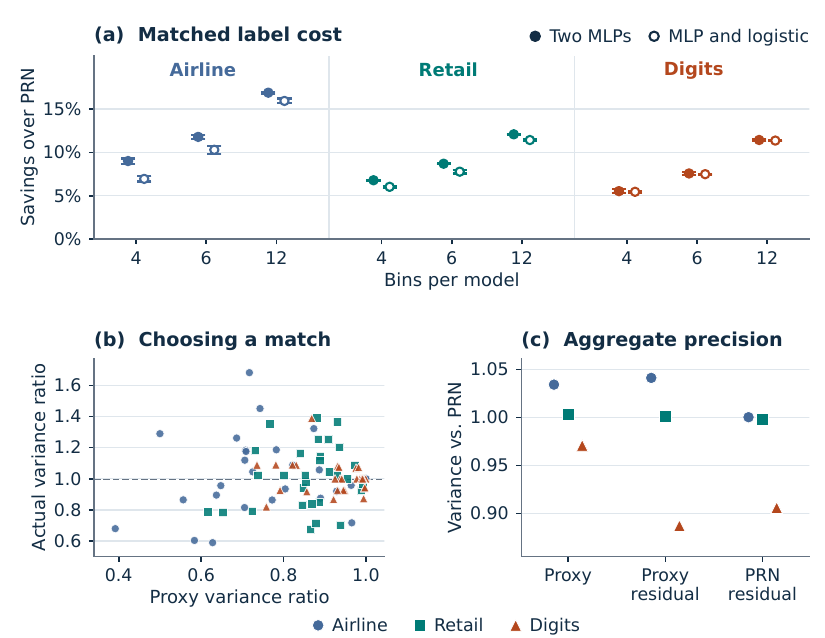}
\caption{Neural evaluation at 15\%. (a) Mean savings with one standard deviation across seeds. Some bars are smaller than the markers. (b) Proxy-selected versus default matching in 90 settings. A point above one on the vertical axis means that actual variance increased. (c) Mean aggregate variance ratios relative to unadjusted PRN. Each data set contributes 30 settings.}
\label{fig:neural}
\end{figure}

\Cref{fig:neural}(a) shows why the bin count matters. With many small bins, a boundary in one partition can separate many of the competitors in the other. The two PRN thresholds then fluctuate differently. Match aligns the competitors. If the two partitions coincide, PRN already achieves full reuse. Predictive accuracy by itself does not determine savings.

\subsection{Independence and the value of an extra label}
\paragraph{Independent bins for the first model}
We convolve the hypergeometric masses in \cref{eq:price} using integer weights. Over the 270 configurations, the mean costs of Match and PRN were 125.26 and 136.32. The mean lower bound $\lb$ was 133.17. The mean of the ratios $R_k$ was 71.83\% with a range of 70.87--74.72\%. Thus independence within A alone rules out most of the available savings on these data. This is a lower bound on the cost penalty. For one draw per bin, \cref{eq:one} gives an exact comparison on the same 90 pairs of partitions. Mean costs were 7.33 for Match, 9.47 with independent A bins and 10.24 for PRN.

\begin{figure}[htbp]
\centering
\includegraphics[width=\linewidth]{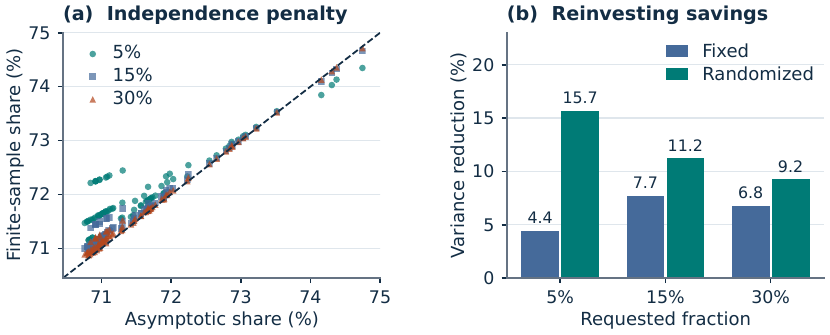}
\caption{Two consequences of sharing ranks. (a) Share of the PRN gap ruled out by the independence bound. The diagonal denotes equality between the asymptotic approximation and the finite calculation. (b) Mean reduction in the variance factor of a single bin mean at the original PRN expected cost. Each fraction covers 90 settings.}
\label{fig:tradeoffs}
\end{figure}

Substituting the observed proportions $d_{jl}/k$ in the limit in \cref{eq:limit} approximated the finite lower-bound share with mean absolute error 0.23 percentage points. Errors averaged 0.45, 0.16 and 0.08 points at 5\%, 15\% and 30\%, respectively (\cref{fig:tradeoffs}a). This comparison checks the approximation to the bound. It does not estimate the unknown optimum under independence at general quotas.

\paragraph{Reinvesting the savings}
Set $D=\prn$ separately for each configuration. Using the largest fixed common quota affordable under matching increases the quota in 215 of 270 cases. Relative to the original quota, the variance factor $1/q-1/k$ falls by 6.30\% on average. Randomizing between adjacent quotas raises the reduction to 12.06\% (\cref{fig:tradeoffs}b). For a constant bin the variance stays zero under both rules. The randomized scheme can spend more than $D$ on one draw. If a reviewer has a strict cap, the fixed quota is the applicable choice.

\subsection{Can predicted risk identify a more precise matching?}
We use the failure indicator or the error of model A on digits as the outcome. For each pair of partitions we construct 32 decompositions by varying the order of bins and records. Default uses the original order. Uniform picks a candidate at random. Proxy minimizes the variance of color means of A's scores. All three incur the same label cost. We calculate the actual design variance using the archived labels and \cref{eq:var}. Each pair of partitions enters once because the common quota factor cancels in variance ratios.

Proxy reduced its own criterion in 85 of 90 settings and tied in five. Actual variance decreased in 36, was unchanged in 17 and increased in 37 relative to Default (\cref{fig:neural}b). Even a substantial reduction in the proxy can coincide with an increase in actual variance. The assumptions behind \cref{eq:proxy} therefore matter in practice.

\begin{table}[htbp]
\centering
\caption{Mean ratios of aggregate design variance to unadjusted PRN variance. Each ratio compares estimates of the same population mean. Values below one favor the listed estimator.}
\label{tab:variance}
\small
\setlength{\tabcolsep}{4.5pt}
\begin{tabular}{lrrrrrr}
\toprule
&\multicolumn{3}{c}{Sample mean}&\multicolumn{3}{c}{Residual correction}\\
\cmidrule(lr){2-4}\cmidrule(lr){5-7}
Data & Default & Uniform & Proxy & PRN & Default & Proxy\\
\midrule
Airline &1.061&1.010&1.034&1.000&1.063&1.041\\
Retail  &1.005&1.007&1.003&0.998&0.998&1.001\\
Digits  &0.972&0.984&0.971&0.906&0.885&0.887\\
\bottomrule
\end{tabular}
\end{table}

On digits, adding the known average uncertainty to the sampled mean residual reduced the mean ratio for Default from 0.972 to 0.885 (\cref{tab:variance}). On airline the corresponding ratios were 1.061 and 1.063. Auxiliary scores can help estimation even when their value for choosing a decomposition is limited. Neither intervention guarantees a reduction for a particular collection.

\subsection{Larger image evaluation and unequal bins}
We trained an MLP and a convolutional neural network (CNN) on the 60,000 training images of Fashion-MNIST \citep{fashion}. With one training run per architecture, test accuracies were 86.59\% and 86.64\%, respectively. On the same 10,000 test images we compare three ways of defining the reports. Confidence uses equal-size bins of one minus maximum probability for both models. Class groups images by the class each model predicts. Mixed uses CNN confidence and MLP predicted classes.

\begin{table}[htbp]
\centering
\caption{Fashion-MNIST test set. The middle columns give expected label counts at 15\%. The final three columns give percentage savings of Match over PRN at each requested fraction. Only the confidence rows attain $L_0$ at all three fractions.}
\label{tab:fashion}
\small
\setlength{\tabcolsep}{3.4pt}
\begin{tabular}{lrrrrrrr}
\toprule
&&\multicolumn{3}{c}{Labels at 15\%}&\multicolumn{3}{c}{Savings (\%)}\\
\cmidrule(lr){3-5}\cmidrule(lr){6-8}
Groups & $t$ & $L_0$ & PRN & Match & 5\% & 15\% & 30\%\\
\midrule
Confidence &10&1500.00&1554.82&1500.00&6.26&3.53&2.29\\
Confidence &20&1500.00&1583.68&1500.00&9.24&5.28&3.46\\
Confidence &50&1500.00&1637.82&1500.00&14.30&8.42&5.58\\
Class      &10&1507.07&1527.02&1515.48&1.37&0.76&0.48\\
Mixed      &10&1505.00&1560.34&1518.97&4.69&2.65&1.73\\
\bottomrule
\end{tabular}
\end{table}

At 15\% with ten bins, Match saves 54.82 labels for confidence reports and 11.54 for predicted classes (\cref{tab:fashion}). Class bins contain 728--1,219 images. The padded matching is legal but fails the certificate for all six Class and Mixed configurations. For Class at 15\%, further improvement over this matching cannot exceed $1515.48-1507.07=8.41$ labels up to rounding. Equal-size confidence bins and predicted classes answer different evaluation questions. Savings are relevant only after the user has chosen which question to ask.

For 50 confidence bins at 5\%, each bin receives ten labels. PRN would require 583.43 labels in expectation. Match requires exactly 500. Spending the PRN expectation as a cap allows 11 labels per bin at a cost of 550. Across the nine confidence configurations, increasing the fixed quota reduces the mean bin variance factor by 6.12\%, compared with 7.51\% for randomized quotas.

\paragraph{Precision of a paired model comparison}
A single image label also resolves the difference $y_i$ between the CNN and MLP error indicators. The CNN alone erred on 398 images and the MLP alone on 403. Their population error difference is $-0.05$ percentage points. To assess uncertainty, we substitute these signed differences in \cref{eq:var} and use the difference of predicted uncertainties for Proxy. We compare with a simple random sample of the same total size and with independent sampling within the CNN bins alone. These reference designs estimate the paired difference without enforcing both sets of bin quotas.

\begin{table}[htbp]
\centering
\caption{Design standard errors of the paired error difference in percentage points with 1,500 labels on Fashion-MNIST. The first two designs need only one sampling frame. The remaining designs satisfy both models' confidence-bin requirements. The range spans 32 decompositions.}
\label{tab:paired}
\small
\setlength{\tabcolsep}{4pt}
\begin{tabular}{rrrrrrr}
\toprule
$t$ & Simple random & CNN bins & Default & Uniform & Proxy & Range\\
\midrule
10 & 0.674 & 0.673 & 0.677 & 0.672 & 0.672 & 0.647--0.688\\
20 & 0.674 & 0.673 & 0.669 & 0.674 & 0.707 & 0.640--0.707\\
50 & 0.674 & 0.673 & 0.641 & 0.667 & 0.636 & 0.569--0.734\\
\bottomrule
\end{tabular}
\end{table}

For Uniform, the reported standard error is the square root of the average conditional variance because all candidate means agree in expectation. At 20 bins, Proxy selected the candidate with the largest actual variance. At 50 bins it improved on Default (\cref{tab:paired}). Even the smallest standard error in the table is over ten times the absolute error difference. The cost saving supports both sets of bin reports, but 1,500 labels provide little precision for ranking these two classifiers.

\subsection{Ablations and limits of rank sharing}
\begin{figure}[htbp]
\centering
\includegraphics[width=\linewidth]{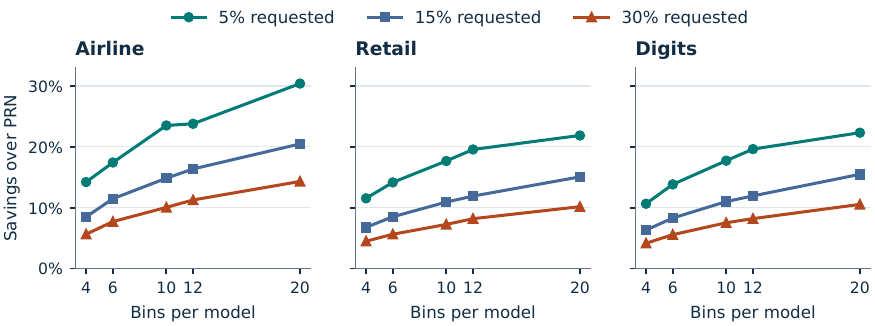}
\caption{Logistic regression and random forest partitions. Each point compares Match and PRN on identical bins and quotas. Curves connect the five tested bin counts. Expected costs are computed by integration.}
\label{fig:bins}
\end{figure}

\paragraph{Completing the matching}
To isolate the effect of the decomposition, we pair logistic regression with a random forest on the two episode collections and digits. We vary $t$ over 4, 6, 10, 12 and 20 and keep all records, giving the first bins one extra record when needed. Match reaches $L_0$ in all 45 conditions (\cref{fig:bins}). Greedy costs less than First-fit in 36 and more in nine. Neither checks whether the remaining edges admit a matching.

At 15\% with 20 airline bins, PRN costs 75.75 labels and Greedy costs 64.89. Direct padding without first matching the larger bins costs 60.32. Aligning the extra color reduces this to 60.24. Direct padding attains the bound in 42 of the 45 configurations. The three exceptions all use this same partition.

\paragraph{Overlapping groups}
For each episode domain the score family contains the lowest 50, 70 and 90 percent of predicted risks for each of these two predictors and one group for each model identifier in the archives. The tool family consists of the eight most frequently used tools with one group per tool. Episodes can appear in multiple groups. For these families we estimate expected label counts with paired simulations.

\begin{table}[htbp]
\caption{Overlapping groups at 15\%. Each row uses 32,768 paired draws. Gain is PRN minus Greedy, with its Monte Carlo standard error. $L$ bounds the unrestricted optimum from below by \cref{eq:bound}.}
\centering\small
\setlength{\tabcolsep}{3.2pt}
\label{tab:irregular}
\begin{tabular}{lrrrr}
\toprule
Family&$L$&PRN&Greedy&Gain (SE)\\
\midrule
Airline scores&60.53&65.03&64.72&.317 (.011)\\
Retail scores&138.40&145.40&144.84&.565 (.016)\\
Airline tools&59.53&64.82&64.60&.217 (.011)\\
Retail tools&139.41&147.25&147.17&.074 (.008)\\
\bottomrule
\end{tabular}
\end{table}

Across all 12 configurations Greedy saves 0.05--0.70 labels, less than 1\% beyond PRN. At 15\% on retail tools it still needs 898 colors for 909 covered records (\cref{tab:irregular}). Most records cannot share a rank under this rule. The gap to the lower bound leaves room for other designs. \ref{app:diagnostics} reports means and upper quantiles at all three fractions and compares alternative count-based designs.

\paragraph{Auditing tool calls}
A tool can execute a request correctly even when the caller specifies the wrong destination. In a controlled Model Context Protocol (MCP) experiment, one check against the intended destination serves both a batch report and a destination report. At 15\%, Match reduces expected checks from 113.59 to 104.90 across 19 reports (\cref{tab:mcp}). \ref{app:mcp} traces the 640 synthetic tickets from submission to verification.

\paragraph{Exact checks}
To separate limitations of Greedy from limitations of rank sharing, \ref{sec:limits} gives an instance where no legal coloring is optimal and proves that deciding attainability of $L_0$ is NP-complete. We also compare with the unrestricted optimum on 50 three-slice chains and 50 random instances. A linear program over subsets and one over membership counts (\cref{eq:transport}) agree to $10^{-7}$ on all 100 instances. The total number of columns falls from 40,504 to 2,168. The bound in \cref{eq:bound} is tight on all chains and on 43 random instances.

\begin{figure}[htbp]
\centering
\includegraphics[width=.71\linewidth]{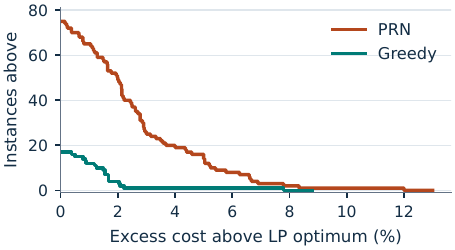}
\caption{Gaps to the unrestricted optimum on 100 small instances. Each curve counts instances exceeding the indicated relative cost gap. The costs come from enumeration and linear optimization.}
\label{fig:small}
\end{figure}

Greedy improves on PRN in 68 instances and attains the optimum in 83, compared with 25 for PRN (\cref{fig:small}). First-fit and Greedy give identical costs on this small suite. On chains, mean Greedy cost is 4.476 compared with 4.464 for the forest construction of \cref{thm:forest}. Thus Greedy can miss the optimum even on a chain.

\section{Discussion}
\paragraph{Choosing a design}
An evaluator should first specify what a reference resolves and which joint properties the reports require. If the target is a set of bin error rates and a single reference determines both models' losses, matching gives exact control of costs for equal bins. Where independence across bins is mandatory, PRN respects that requirement for disjoint bins. The independence bound then limits the benefit of searching for a cheaper alternative. Where the primary goal is aggregate error, the variance of color means is relevant, and a per-bin precision calculation alone can be misleading.

\paragraph{Scope and limitations}
All guarantees condition on a fixed collection and a prespecified family of reports. Changing bins after inspecting sampled errors can invalidate the individual sampling laws. The results do not cover adaptive acquisition, independent repeat ratings or errors in the reference labels. The unit-cost calculation omits model training and review difficulty. Savings over PRN are largest in these experiments for many small, crossing bins at low quotas. The overlapping groups illustrate why a label budget should be evaluated on the intended groups before investing in a new sampler.

The two-model guarantee depends on a bipartite representation. Additional models can create constraints that preclude a common palette. Even for two models, the exact optimization with independence on both sides and the choice of a precise decomposition under unreliable risk estimates remain open here.

\section{Conclusion}
Sharing priorities among records that never compete preserves every uniform bin sample and can reduce duplicate labeling. For two equal-size partitions, matching achieves the minimum possible cost. The gain comes with dependence across bins. Its price can be quantified in labels, while its effect on an aggregate estimate depends on the outcomes. Reporting these two quantities separately makes the design decision explicit.

% \section*{Funding}
% This research did not receive any specific grant from funding agencies in the public, commercial, or not-for-profit sectors.

% \section*{Declaration of competing interest}
% The authors declare that they have no known competing financial interests or personal relationships that could have appeared to influence the work reported in this paper.

\section*{Data and code availability}
The accompanying reproducibility package includes code, derived episode features, prediction scores, the synthetic MCP ledger, numerical results and verification scripts. The four historical archives are available from the \href{https://github.com/sierra-research/tau-bench/tree/59a200c6d575d595120f1cb70fea53cef0632f6b/historical_trajectories}{official $\tau$-bench repository} at commit \texttt{59a200c6}. The image data are available from \href{https://doi.org/10.24432/C50P49}{UCI} and the \href{https://github.com/zalandoresearch/fashion-mnist}{Fashion-MNIST repository}.

\section*{Declaration of Generative AI Use}
The authors used AI to  check mathematical arguments and   write experimental code. It also helped revise the manuscript. No generative model assigned reference labels or selected samples. The authors are responsible for the content of the article.

\appendix
\section{Exact cost with independent samples for one model}\label{app:transport}
Fix the assumptions of \cref{thm:price}. For a column $l$ write $X_l=(X_{jl})_j$ for the counts contributed by the independent A samples. Let $Z_l$ have the multivariate hypergeometric law of the counts in a uniform $q$-subset of $B_l$ across cells of sizes $(d_{jl})_j$. Let $\Gamma_l$ be the couplings of the product law of $X_l$ and this law of $Z_l$. Then
\begin{equation}
 \opt_{\rm A}=tq+\sum_{l=1}^t
 \min_{\gamma\in\Gamma_l}\E_{\gamma}\sum_{j=1}^t (Z_{jl}-X_{jl})_+ .
 \label{eq:indopt}
\end{equation}
Indeed each cell needs at least its positive deficit. To attain the sum of minima, first sample the A bins independently. For each $l$, draw $Z_l$ from an optimal conditional law given $X_l$, using fresh randomness. In each cell, retain a uniform subset of the A selections if there are too many, and otherwise add a uniform subset of the remaining records to meet $Z_{jl}$. Conditional on $X_l$, the A selections in this column are independent uniform subsets within their respective cells. The operation is invariant under arbitrary within-cell permutations. Consequently conditional on $Z_l$ every configuration with those counts is equally likely. The specified law of $Z_l$ gives the required B marginal. Counts from different columns of A can depend on each other, as can the final B samples. The argument does not extend directly to independence on both sides.

There is another case of equality in \cref{eq:price}. Suppose each B bin intersects at most two A bins. For two cells, take $Z_{1l}=X_{1l}$ and $Z_{2l}=q-X_{1l}$ after indexing the two incident rows locally. This gives exactly the required multivariate hypergeometric law. Only the second cell may have a deficit, which equals $(q-M_l)_+$. The one-cell case is immediate. Thus the lower bound is exact at every quota in this setting.

\section{Proof of the asymptotic comparison}\label{app:limit}
Set $p_k=q/k$ and $b_k=\sqrt{k p(1-p)/\pi}$. We calculate the two excess costs in \cref{eq:share} on this scale.

\paragraph{Independent counts}
Write $w_{jl,k}=d_{jl}/k$. The variance of $X_{jl}$ is
$q(k-q)w_{jl,k}(1-w_{jl,k})/(k-1)$.
For $0<w_{jl}<1$, the variance grows linearly in $k$. Thus the hypergeometric central limit theorem \citep[Theorem~2.1]{lahiri} gives convergence of $(X_{jl}-\E X_{jl})/\sqrt{k}$ to a centered normal with variance $p(1-p)w_{jl}(1-w_{jl})$. For $w_{jl}=0$ or 1 the centered term converges to zero in mean square. Independence across $j$ gives the limit of each column sum. Bounded second moments imply uniform integrability for absolute first moments. Taking normal absolute moments yields
\begin{equation}
 \frac{\lb-tq}{b_k}\ \longrightarrow\
 \frac{1}{\sqrt{2}}\sum_l\sqrt{1-\sum_j w_{jl}^2}.
 \label{eq:fluct}
\end{equation}

\paragraph{Shared record priorities}
Fix a record in a cell of size $d>0$. Exclude its priority and let $T_A,T_B$ be the $q$th order statistics of its remaining competitors in each bin. Eventually $q<k$. The focal priority is independent of these thresholds. Since $\E T_A=\E T_B=p_k$, its expected contribution above $p_k$ equals $\E|T_A-T_B|/2$.

For either threshold $T$, let $Z$ count its $k-1$ competitors below $p_k$. Conditional on $Z\ge q$ and its value, $T/p_k$ has law $\mathrm{Beta}(q,Z+1-q)$. For $Z<q$, $(T-p_k)/(1-p_k)$ has law $\mathrm{Beta}(q-Z,k-q)$. The beta means and variances give
\begin{align*}
 \Var(T\mid Z)&=O\big((|Z-q|+1)/k^2\big),\\
 \left|\E[T\mid Z]-p_k+(Z-q)/k\right|
 & =O\big(k^{-1}+(Z-q)^2/k^2\big).
\end{align*}
The denominators in the beta means are bounded below by a positive multiple of $k$ because $p$ is interior. As $\E(Z-q)^2=O(k)$, Cauchy--Schwarz gives
$\sqrt{k}\,\E|T-p_k+(Z-q)/k|\to0$.

The $d-1$ other priorities shared by both rows cancel in $Z_A-Z_B$. The remainder is a difference of two independent $\mathrm{Bin}(k-d,p_k)$ counts. If $d/k\to w<1$, its value divided by $\sqrt{k}$ converges to a centered normal with variance $2(1-w)p(1-p)$ and has bounded second moments. If $w=1$ it vanishes in mean square. Therefore
\[
 \sqrt{k}\,\E|T_A-T_B|/2\ \longrightarrow\
 \sqrt{(1-w)p(1-p)/\pi}.
\]
Weighting by cell sizes and summing over the fixed number of cells gives
$(\prn-tq)/b_k\to\sum_{jl} w_{jl}\sqrt{1-w_{jl}}$.
Cells with vanishing weight contribute zero, including those empty along a subsequence. The limit is positive by hypothesis. Divide \cref{eq:fluct} by this limit and apply concavity of the square root in each column with weights $w_{jl}$ to obtain \cref{eq:limit}.
\section{Limits of rank sharing}
\label{sec:limits}
Can a different design always attain the inclusion bound when a common color set is impossible? Two results separate that question from finding a coloring.

\paragraph{A coupling that no coloring realizes at the bound}
Take the 15 edges of the complete graph on six vertices as records. Each of its 15 perfect matchings is a slice of size three with quota one. Pick a vertex uniformly and in each matching take the edge incident to it. Every row is uniform and the union is a star of size five, attaining $L_0$. In a legal coloring, edges of the same color must intersect since disjoint edges extend to a perfect matching. A pairwise intersecting edge family is contained in a star or a triangle. Three colors could cover all 15 edges only with three disjoint full stars, which is impossible. All rows belong to one component since disjoint edges co-occur and two intersecting edges have a common disjoint edge. \Cref{thm:cert} rules out equality for any legal coloring.

\begin{theorem}[Hardness of attaining the bound]\label{thm:np}
Fix any integers $k\ge3$ and $1\le q<k$. For slices all of size $k$ with quota $q$, deciding whether $\opt=L_0$ is NP-complete, even allowing unrestricted joint laws.
\end{theorem}
\begin{proof}
Reduce from graph 3-colorability \citep{garey}. For each vertex $v$ create a row of three records $(v,c)$, $c\in\mathbb Z_3$. For every edge $uv$ and $c$, create a row consisting of $(u,c),(v,c)$ and a new private record. Append the \emph{same} $k-3$ additional records to every row.

Given a proper coloring $g$, assign rank color $c+g(v)$ modulo three to $(v,c)$. Fill each private position with the missing color and give the additional records distinct new colors. Every row has the same $k$ colors.

Conversely, equality forces every record to be selected in all its rows or none, since all inclusion probabilities are $q/k$. Put $r=1$ if $q\le k-2$ and $r=2$ otherwise. For any fixed row the probability of selecting exactly $q-r$ additional records is
\[
 \rho=\binom{k-3}{q-r}\binom{3}{r}/\binom{k}{q}>0 .
\]
By consistency, on this event every row selects exactly $r$ of its original three records. In a vertex row use the unique selected index as its color if $r=1$, or the unique omitted index if $r=2$. If two adjacent vertices had the same color, their corresponding edge row would have two selected or two omitted records, respectively, a contradiction.

For fixed $k$ the marginal constraints number at most $m\binom{k}{q}$ plus normalization. An optimal basic feasible solution uses at most this many tuples. With a zero-one constraint matrix and fixed marginal denominators, determinant bounds give polynomial bit length for the masses. The tuples and masses are a polynomial certificate.
\end{proof}
The full subset law ensures $\rho>0$. Moreover, on an uncolorable input the event in the proof forces at least one discrepancy between a row and the union $U$. Since
$\E\sum_j (|A_j\cap U|-q)=\sum_i |J(i)|(\Prob(i\in U)-q/k)$,
the gap is at least $\rho/\max_i |J(i)|$.

\section{Lower bounds beyond inclusion probabilities}
\label{sec:counts}
The rank test certifies a particular design. To benchmark other designs we compress the optimization itself.
Let a membership atom $a$ consist of all records occurring in precisely the slices $J_a$. Keep nonempty atoms with $J_a\ne\varnothing$ and denote their sizes by $b_a$. Let $X_{ja}=|S_j\cap a|$ for $j\in J_a$ and set other entries to zero. The row vector $X_j$ has a known probability mass function
\begin{equation}
 P_j(x)=\frac{\prod_{a:j\in J_a}\binom{b_a}{x_a}}{\binom{N_j}{q_j}},
 \qquad \sum_a x_a=q_j,
 \label{eq:row}
\end{equation}
on feasible counts. Write $\Pi(P_1,\ldots,P_m)$ for all joint laws with these row marginals.
\begin{theorem}[Exact count reduction]\label{thm:counts}
For arbitrary overlaps and quotas,
\begin{equation}
 \opt=\min_{\pi\in\Pi(P_1,\ldots,P_m)}
 \E_\pi\sum_a\max_{j\in J_a}X_{ja}.
 \label{eq:transport}
\end{equation}
Any candidate coupling can be realized at its indicated cost using one independent random permutation per atom.
\end{theorem}
\begin{proof}
Every feasible sample has the row marginal in \cref{eq:row} by counting subsets. Its union uses at least the largest requested count in each atom. Conversely, draw a count array from $\pi$, then independently permute the records of each atom uniformly. Give row $j$ the first $X_{ja}$ records of that permutation. All prefixes in one atom are nested, so their union attains its maximum count. For a specified subset with count vector $x$, the conditional selection probability within a row is $\prod_{a:j\in J_a}\binom{b_a}{x_a}^{-1}$. Multiplication by \cref{eq:row} gives \cref{eq:law}.
\end{proof}

This replaces subsets with at most $\prod_{a:j\in J_a}(1+\min\{q_j,b_a\})$ count vectors per row, which can still be exponential. Price-weighted maxima work if we split atoms by price.

\subsection{A lower bound that is exact on forests}
Define $H_{ja}\sim\hg(N_j,b_a,q_j)$ and
\begin{equation}
 L=\sum_a\sum_{t=1}^{b_a}\max_{j\in J_a}\Prob(H_{ja}\ge t).
 \label{eq:bound}
\end{equation}
The tail-sum formula gives $\opt\ge L\ge L_0$. A union of threshold events has probability at least the largest marginal probability. Moving the maximum outside the sum over levels recovers \cref{eq:inclusion}.

The bound can be strictly stronger. Take slices of sizes four and six sharing exactly two records with quotas two and three. For the common atom the tails at levels one and two are $(5/6,1/6)$ and $(4/5,1/5)$. Its contribution is $31/30$ instead of one. Since private atoms have one incident slice, the additional $1/30$ cannot be recovered elsewhere.

\begin{theorem}[Forest exactness]\label{thm:forest}
If the bipartite incidence graph on slices and atoms, with edges $j\sim a$ for $j\in J_a$, is a forest, then $\opt=L$.
\end{theorem}
\begin{proof}
Specify a local law at each slice by \cref{eq:row}. At each atom take a uniform $U$ and set all incident counts to their individual inverse CDFs at $U$. All tails at a fixed level are nested, giving the atom's lower bound. The two local laws at either end of every incidence edge agree on its scalar count. Root each tree and draw the root law. On entering a child, draw its local law conditional on the already sampled edge variable. The law of total probability restores the child's unconditional law, and the tree prevents any other prior constraint. This glues all local laws into one joint distribution. Apply \cref{thm:counts}.
\end{proof}
\section{Computational methods}\label{app:replay}
\paragraph{Integration for two partitions}
Consider a fixed record whose two rows have sizes $a,b$, quotas $q,r$ and $c$ common colors, including the focal color. Conditional on focal priority $u$, the number $H$ of earlier common competitors is $\mathrm{Bin}(c-1,u)$. The private counts are independent binomials with sizes $a-c,b-c$ and probability $u$, independently of $H$. Write $F_n(x;u)$ for the corresponding binomial CDF, defined as zero below zero and one at or above $n$. Set $F_A=F_{a-c}(q-1-h;u)$ and $F_B=F_{b-c}(r-1-h;u)$. The probability of paying for this record is
\[
 \int_0^1\sum_{h=0}^{c-1}\binom{c-1}{h}u^h(1-u)^{c-1-h}
 (F_A+F_B-F_A F_B)\,du .
\]
The degree is at most $a+b-c-1$. We integrate in floating point with $\lceil(a+b-c)/2\rceil$ Gauss--Legendre nodes. Multiply each probability by the number of records in the corresponding intersection and sum. For PRN, $c$ equals the intersection size. For Match in the regular case, two size-$k$ rows share $k$ colors even if they share only one record. In small instances with arbitrary numbers of rows we instead enumerate all subsets of the $d$ distinct competing colors for a focal item. Each specific subset of size $h$ precedes the focal priority with probability $1/[(d+1)\binom{d}{h}]$ if all remaining colors follow it. Our implementation sums over the predecessor sets for which at least one row selects the focal item.

We compared integration with enumeration for 27 small two-partition designs to tolerance $10^{-8}$. For the independent-bin bound we use integer convolution of the coefficients $\binom{d_{jl}}{x}\binom{k-d_{jl}}{q-x}$ over $j$, dividing by $\binom{k}{q}^t$ at the end.

\paragraph{Exhaustive and optimization checks}
We enumerate the 321 unordered families of three distinct nonempty slices covering four labeled records and all 3,620 resulting positive quota configurations, including censuses. For each family we enumerate legal partitions of the records into rank classes, identifying colorings that differ only by renaming. For each of the resulting 7,480 designs we then enumerate all priority orders. Integer frequencies verify that every feasible subset of every slice appears equally often. The criterion in \cref{eq:cert} agrees with exact attainment in every case, with 6,523 successes. Of 4,332 legal single merges, 726 strictly lower cost. None increases any individual inclusion probability in the union. This check uses neither the LP solver nor quadrature.
For each chain draw four disjoint block sizes independently and uniformly from one through three. Row $j$ contains blocks $j$ and $j+1$. For each random instance include the first two records in every row and include each of five additional records independently with probability 0.55 per row. Draw the quotas independently and uniformly between one and the row size minus one. The solver uses the HiGHS linear programming backend in SciPy.

\paragraph{Training}
The two MLPs in \cref{sec:data} use ReLU activations, Adam with initial learning rate 0.001, batch size 200 and regularization parameter $10^{-4}$. After an initial run at tolerance $10^{-4}$ reached the iteration cap, all reported fits use training-loss tolerance $10^{-3}$, ten iterations without sufficient improvement and a 1,500-epoch cap. The fits took 45--335 epochs. Logistic regression uses $C=1$ and at most 1,000 iterations. Forests have 200 trees and seed 19, with minimum leaf size eight for episodes and one for digits.

For Fashion-MNIST, divide pixel intensities by 255. The MLP maps 784 inputs through 128 ReLU units to ten logits. The CNN uses two padded $3\times3$ convolutions with 8 and 16 channels, each followed by a ReLU and $2\times2$ max pooling. A 64-unit ReLU layer precedes the ten outputs. For each model we use cross-entropy, five epochs of Adam at 0.001 with batches of 256, initialization seed 2147 and shuffling seed 1953. Both runs use PyTorch on a CPU.

\paragraph{Randomization and reproducibility}
The default matching solves a binary-cost assignment on the nonempty cells at each step and takes the last available record from each chosen cell. Candidate $r=1,\ldots,31$ independently permutes the two lists of bins and then the record order with a NumPy generator seeded at $7390+r$. Proxy breaks ties within $10^{-15}$ in favor of the earliest candidate. For irregular groups, use a single priority array and give each color the priority of its first record in the original order. Seeds are $129000+100i+h$, where $i=0,1,2,3$ indexes airline scores, airline tools, retail scores and retail tools, respectively, and $h$ is the integer percentage. For the paired comparisons in \cref{tab:irregular} and \cref{tab:irregular-full}, the standard error is the sample standard deviation of paired differences divided by $\sqrt{32768}$.

\paragraph{Software and figures}
Matplotlib 3.10.8 renders the example from its membership lists and all plots from the numerical tables. We use NumPy 2.4.1, SciPy 1.17.1, scikit-learn 1.8.0 and PyTorch 2.11.0.

\section{Additional experiments on overlap and label budgets}\label{app:diagnostics}
\setcounter{figure}{0}
\setcounter{table}{0}
\renewcommand{\theHfigure}{supp.\Alph{section}.\arabic{figure}}
\renewcommand{\theHtable}{supp.\Alph{section}.\arabic{table}}
% Generated by code/neuro_appendix.py from archived numerical tables.
\newcommand{\IrregularRows}{%
Air scores & 396/362 & 5 & 21.08 & 23.54 & 23.33 & 23.33 & 0.214 (0.007) & 27/27 \\
 &  & 15 & 60.53 & 65.03 & 64.72 & 64.72 & 0.317 (0.011) & 71/70 \\
 &  & 30 & 120.50 & 126.27 & 125.89 & 125.89 & 0.379 (0.014) & 134/133 \\
\addlinespace[3pt]
Air tools & 381/358 & 5 & 21.44 & 24.41 & 24.29 & 24.28 & 0.122 (0.008) & 29/28 \\
 &  & 15 & 59.53 & 64.82 & 64.60 & 64.60 & 0.217 (0.011) & 71/71 \\
 &  & 30 & 116.36 & 123.23 & 122.98 & 122.98 & 0.248 (0.014) & 131/130 \\
\addlinespace[3pt]
Retail scores & 912/829 & 5 & 47.08 & 51.08 & 50.72 & 50.72 & 0.355 (0.010) & 56/55 \\
 &  & 15 & 138.40 & 145.40 & 144.84 & 144.84 & 0.565 (0.016) & 154/153 \\
 &  & 30 & 275.38 & 284.29 & 283.59 & 283.59 & 0.696 (0.020) & 295/293 \\
\addlinespace[3pt]
Retail tools & 909/898 & 5 & 47.31 & 52.24 & 52.20 & 52.19 & 0.051 (0.005) & 57/57 \\
 &  & 15 & 139.41 & 147.25 & 147.18 & 147.17 & 0.074 (0.008) & 155/155 \\
 &  & 30 & 275.55 & 285.84 & 285.75 & 285.74 & 0.104 (0.010) & 296/296 \\
}
\newcommand{\ArchiveRows}{%
Airline & 200 & 400 & 204 & 396 & 33 & 231 & 33 \\
Retail & 460 & 920 & 468 & 912 & 76 & 297 & 76 \\
}
\newcommand{\ExchangeRows}{%
Air scores & 5 & 21.08 & 92.89 & 39.19 & 25.54 & 23.56 & 23.52 & 23.52 & 0.025 (0.002) \\
 & 15 & 60.53 & 218.70 & 91.50 & 68.40 & 65.09 & 65.08 & 65.08 & 0.005 (0.001) \\
 & 30 & 120.50 & 317.16 & 159.56 & 130.62 & 126.30 & 126.28 & 126.28 & 0.002 (0.001) \\
\addlinespace[3pt]
Air tools & 5 & 21.44 & 62.13 & 44.58 & 26.09 & 24.41 & 24.38 & 24.38 & 0.015 (0.002) \\
 & 15 & 59.53 & 155.96 & 100.96 & 67.36 & 64.84 & 64.77 & 64.77 & 0.000 (0.000) \\
 & 30 & 116.36 & 252.51 & 169.12 & 126.60 & 123.16 & 123.24 & 123.24 & 0.000 (0.000) \\
\addlinespace[3pt]
Retail scores & 5 & 47.08 & 212.03 & 77.50 & 54.34 & 51.10 & 51.07 & 51.07 & 0.003 (0.001) \\
 & 15 & 138.40 & 503.51 & 188.87 & 150.91 & 145.33 & 145.40 & 145.40 & 0.001 (0.001) \\
 & 30 & 275.38 & 732.62 & 339.67 & 291.48 & 284.35 & 284.28 & 284.28 & 0.000 (0.000) \\
\addlinespace[3pt]
Retail tools & 5 & 47.31 & 187.38 & 84.01 & 55.70 & 52.18 & 52.26 & 52.26 & 0.002 (0.001) \\
 & 15 & 139.41 & 463.17 & 199.50 & 153.18 & 147.33 & 147.25 & 147.25 & 0.000 (0.000) \\
 & 30 & 275.55 & 708.01 & 351.84 & 293.18 & 285.88 & 285.79 & 285.79 & 0.000 (0.000) \\
\addlinespace[3pt]
Air pairs & 5 & 16.00 & 58.41 & 23.73 & 16.00 & 21.58 & 19.01 & 18.06 & 3.512 (0.027) \\
 & 15 & 40.00 & 127.17 & 51.84 & 40.00 & 48.51 & 44.32 & 43.20 & 5.373 (0.033) \\
 & 30 & 80.00 & 201.70 & 95.35 & 80.00 & 90.90 & 85.26 & 84.03 & 6.917 (0.042) \\
\addlinespace[3pt]
Retail pairs & 5 & 32.00 & 118.24 & 43.19 & 32.00 & 40.02 & 36.00 & 34.95 & 5.065 (0.033) \\
 & 15 & 92.00 & 292.58 & 110.21 & 92.00 & 104.93 & 97.99 & 96.67 & 8.219 (0.055) \\
 & 30 & 184.00 & 464.20 & 207.21 & 184.00 & 200.53 & 191.42 & 189.84 & 10.724 (0.070) \\
\addlinespace[3pt]
MCP & 5 & 32.00 & 118.72 & 43.20 & 32.00 & 40.03 & 36.00 & 34.97 & 5.075 (0.038) \\
 & 15 & 96.00 & 305.92 & 114.55 & 96.00 & 109.21 & 102.07 & 100.75 & 8.411 (0.059) \\
 & 30 & 192.00 & 486.34 & 215.89 & 192.00 & 208.92 & 199.68 & 198.02 & 10.906 (0.063) \\
}
\newcommand{\OracleRows}{%
Airline & 16 & 0.182 & 0.182 & 0.182 \\
 & 40 & 0.455 & 0.455 & 0.455 \\
 & 80 & 0.909 & 0.909 & 0.909 \\
\addlinespace[3pt]
Retail & 32 & 0.842 & 1.348 & 1.466 \\
 & 92 & 2.421 & 3.876 & 4.214 \\
 & 184 & 4.842 & 7.752 & 8.428 \\
\addlinespace[3pt]
MCP & 32 & 0.700 & 0.821 & 0.886 \\
 & 96 & 2.100 & 2.463 & 2.658 \\
 & 192 & 4.200 & 4.926 & 5.313 \\
}

\subsection{Costs and upper quantiles on overlapping groups}
\Cref{tab:irregular-full} extends \cref{tab:irregular} to all three sampling fractions. Each comparison uses the same array of random priorities across methods within a draw. The tool groups exclude episodes that use none of the eight most frequent tools. Thus 381 of 396 airline episodes and 909 of 912 retail episodes contribute to those comparisons.

\begin{table}[htbp]
\centering
\caption{Label counts from 32,768 paired draws per row. $N/h$ gives covered records and Greedy colors, $f$ is the requested percentage and $L$ is the lower bound in \cref{eq:bound}. Gain is PRN minus Greedy with its Monte Carlo standard error. The final column gives empirical 95th percentiles for PRN and Greedy, respectively.}
\label{tab:irregular-full}\par\smallskip
\footnotesize
\setlength{\tabcolsep}{2.8pt}
\begin{tabular}{@{}llrrrrrrr@{}}
\toprule
Family & $N/h$ & $f$ & $L$ & PRN & First-fit & Greedy & Gain (SE) & 95th\\
\midrule
\IrregularRows
\bottomrule
\end{tabular}
\end{table}

At 15\% the retail score groups have the largest mean gain, 0.565 labels. Yet both empirical 95th percentiles are 154. The per-record guarantee in \cref{thm:merge} concerns expectations. It gives no ordering of upper quantiles. First-fit and Greedy also tend to agree when most records require separate colors.

\subsection{Archived episodes and controlled pool designs}
\Cref{tab:archive} reports the two domains before and after holding out tasks. To study overlap under controlled conditions we retain trials 0 through 3 of each evaluation task for each archived model. Within a model we order records by logistic failure score, then by task and trial, and form four equal pools. This gives 264 airline and 608 retail records. The full evaluation sets remain in use for the score and tool groups.

\begin{table}[htbp]
\centering
\caption{Archived episodes by domain. The model columns count all executions. Tasks and failures refer to the held-out set. The final column gives the size of one pool in the controlled design.}
\label{tab:archive}\par\smallskip
\small
\setlength{\tabcolsep}{3.3pt}
\begin{tabular}{@{}lrrrrrrr@{}}
\toprule
Domain & GPT-4o & Sonnet-35-new & Train & Held out & Tasks & Failures & $b$\\
\midrule
\ArchiveRows
\bottomrule
\end{tabular}
\end{table}

In each domain, pair every pool of one model with every pool of the other. Each of the 16 reports covers the union of two pools of size $b$. The MCP rows apply the same construction to eight batches of 80 synthetic tickets. \ref{app:mcp} gives the verification rule and a second design based on the submitted destinations.

For a common quota $q=\lceil 2bf\rceil$ with $f$ expressed as a fraction, each report requires a uniform sample from $2b$ records. Give each pool on the left the same $b$ colors and each pool on the right a disjoint common set of $b$ colors. Each report sees all $2b$ colors, and each winning color labels four records. This design, denoted Color, costs exactly $4q$ and attains $L_0=L$. It provides a known optimum for evaluating more general methods.

\subsection{Comparing alternative sampling procedures}
The independent baseline in \cref{tab:exchange} draws each report separately and caches duplicate labels. Prefix draws the count vectors in \cref{eq:row} independently across reports, then uses the common random permutation of each membership atom in \cref{thm:counts}. Glue coordinates the counts as well. It visits one atom at a time, preferring an atom touching a previously visited report. Each such report uses the same fresh uniform quantile for its hypergeometric count conditional on its remaining quota and population.

When new reports first enter at an atom, select the previously visited incident report of smallest index as an anchor. Let $x$ be its count and $F$ the unconditional distribution function of that count. For a fresh uniform $V$, use $F(x-1)+V[F(x)-F(x-1)]$ as the common quantile for the new reports. If there is no anchor, use a fresh uniform. Randomizing within the jump of $F$ gives a uniform quantile, so the first count has the required marginal. Subsequent conditional draws recover each report's full count law. The resulting cost can exceed PRN when the incidence graph contains cycles.

\paragraph{Batch exchange}
Starting from $B=32$ independent PRN proposals, permute entire count vectors across proposals. For a block $D$ of reports, let $h_{ra}$ be the largest count at atom $a$ among reports outside $D$ in position $r$. Let $g_{sa}$ be the largest count within $D$ in position $s$. The cost of pairing those two parts is $M_{rs}=\sum_a\max\{h_{ra},g_{sa}\}$.

\begin{algorithm}[htbp]
\caption{Batch exchange for the count-based comparisons}
\label{alg:exchange}
\begin{algorithmic}[1]
\STATE Generate $B$ independent PRN count arrays.
\FOR{each block $D$ in three sweeps}
\STATE Form $M$ and find a permutation $\sigma$ minimizing $\sum_r M_{r,\sigma(r)}$.
\IF{the minimum is smaller than $\sum_r M_{rr}$}
\STATE Simultaneously move the counts of block $D$ from $\sigma(r)$ to $r$ for all $r$.
\ENDIF
\ENDFOR
\STATE Select one position uniformly from the $B$ positions.
\STATE Realize its counts using fresh random prefixes as in \cref{thm:counts}.
\end{algorithmic}
\end{algorithm}

The singleton procedure (One) visits one report at a time. Block additionally visits consecutive blocks of lengths two, three and four, followed by the four residue classes of the report index modulo four. Each update preserves every report's empirical distribution of count vectors. The uniform final draw in \cref{alg:exchange} therefore recovers its required marginal after averaging over batches. Each update can retain the identity permutation, so the mean cost cannot increase. Selecting the cheapest position would invalidate the argument.

\begin{table}[htbp]
\centering
\caption{Expected distinct labels for seven families at three requested percentages $f$. Ind.\ denotes independent draws. One and Block report costs after three sweeps. Gain is the reduction from Block's own PRN initialization, with standard error across 200 independent batches. $L$ is exact in the last three families.}
\label{tab:exchange}\par\smallskip
\footnotesize
\setlength{\tabcolsep}{2.6pt}
\begin{tabular}{@{}lrrrrrrrrr@{}}
\toprule
Family & $f$ & $L$ & Ind. & Prefix & Glue & PRN & One & Block & Gain (SE)\\
\midrule
\ExchangeRows
\bottomrule
\end{tabular}
\end{table}

The independent cost follows from inclusion probabilities. Prefix, Glue and the irregular-group PRN column use 4,000 draws per configuration, separate from the paired simulation in \cref{tab:irregular-full}. For pool pairs, the PRN column is integrated as described below. The two exchange methods share PRN initializations within each batch. We average over all final positions and estimate uncertainty from the 200 batch means. Subtracting the displayed Block and PRN columns would compare different runs. 

At 15\%, Block saves at most 0.005 labels on the irregular groups and 5.373 to 8.411 on the three controlled designs.

\subsection{Fixed quotas and mixtures under expected budgets}\label{app:decisions}
For the pool pairs consider a focal record with PRN priority $u$. The number $A$ of competitors preceding it in its pool is $\mathrm{Bin}(b-1,u)$. The four counts $B_l$ in opposite pools are independent $\mathrm{Bin}(b,u)$ variables independent of $A$, conditional on $u$. At least one report selects the record exactly when $A+\min_l B_l<q$. Thus the two baseline costs are
\begin{align*}
 \prn(q)&=8b\int_0^1\Prob(A+\min_l B_l<q\mid u)\,du,\\
 C_{\rm ind}(q)&=8b[1-(1-q/(2b))^4].
\end{align*}
We integrate the polynomial of degree at most $5b-1$ using $\lceil 5b/2\rceil$ Gauss--Legendre nodes. For each method take the largest common quota with expected cost at most $D$. Apply the deterministic test in \cref{eq:test} with $\alpha=0.05$, $m=16$ and thresholds 0.50 for episode failure and 0.20 for discrepancies in the MCP experiment. A true certification is a rejection for a report whose actual rate is at most its threshold. We sum the exact hypergeometric rejection probabilities for those reports.

\begin{figure}[htbp]
\centering
\includegraphics[width=\linewidth]{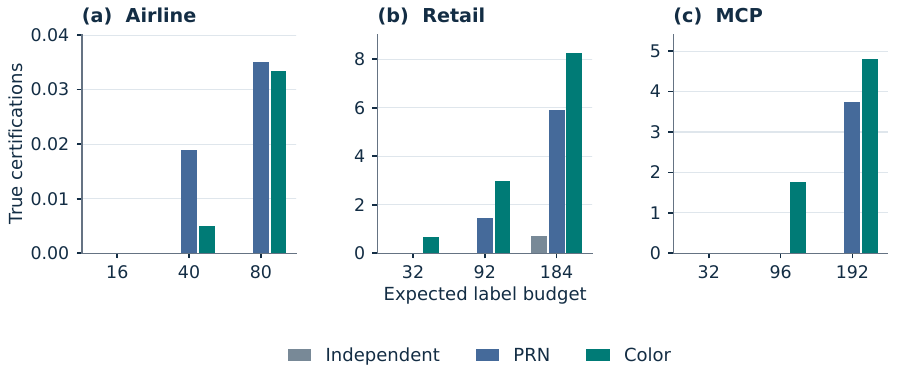}
\caption{Expected numbers of true certifications under the largest affordable fixed quota. Each panel uses a separate vertical scale. A missing bar denotes zero. All budgets constrain expected distinct labels.}
\label{fig:budget-fixed}
\end{figure}

At a retail budget of 92, Color affords 23 labels per report and PRN affords 19. The expected number of true certifications rises from 1.44 to 2.96 (\cref{fig:budget-fixed}). On airline at budget 40, the corresponding quotas are ten and eight, but the expected number falls from 0.019 to 0.005. The integer rejection threshold can stay fixed as the sample grows. A larger quota can then reduce the power of this discrete test even though it reduces the variance factor of a bin mean.

\paragraph{An oracle benchmark}
Write $T(q)$ for the expected number of true certifications at quota $q$. For a design with expected cost $C(q)$, optimize over quota probabilities $\pi_q$ by solving
\[
 \max_{\pi_q\ge0}\sum_{q=0}^{2b}\pi_q T(q)
 \quad\text{subject to}\quad
 \sum_q\pi_q=1,\qquad\sum_q\pi_q C(q)\le D .
\]
Set $T(0)=C(0)=0$. This calculation uses the unknown failure totals to evaluate $T(q)$. It gives an upper benchmark for the specified class of mixtures. The adjacent-quota rule in \cref{sec:variance} instead uses only the available budget and targets the variance of a sample mean.

\begin{table}[htbp]
\centering
\caption{Oracle expected numbers of true certifications when the quota may be randomized. The budgets $D$ match \cref{fig:budget-fixed}. The optimization permits skipping all reports on some draws.}
\label{tab:oracle}\par\smallskip
\small
\begin{tabular}{@{}lrrrr@{}}
\toprule
Family & $D$ & Independent & PRN & Color\\
\midrule
\OracleRows
\bottomrule
\end{tabular}
\end{table}

For airline, all three methods in \cref{tab:oracle} have the same optimum at each budget. These values can be attained by mixing a census with no sampling. A census costs 264 labels and gives three true certifications. At budget 40, this mixture conducts the census with probability $40/264$, giving $3(40/264)=0.455$ expected true certifications after rounding. It would violate a hard cap of 40 on a census draw.

\clearpage
\section{Auditing tool calls with the Model Context Protocol}\label{app:mcp}
\setcounter{figure}{0}
\setcounter{table}{0}
\newcommand{\TicketRows}{%
5 & 4 & 3--4 & 67 & 35 & 65.25 & 42.63 & 37.38 & 37.30 & 12.51 \\
15 & 12 & 9--10 & 197 & 101 & 181.85 & 113.59 & 105.02 & 104.90 & 7.65 \\
30 & 24 & 17--19 & 388 & 196 & 329.20 & 213.20 & 202.22 & 202.07 & 5.22 \\
}

\subsection{What counts as a correct tool call?}
Ticket 86 was intended for destination 2. The client submitted 3, the tool replied \texttt{stored}, and the database contained 3. The write succeeded, yet the ticket was misrouted. Acknowledgment alone cannot resolve this distinction. All reports covering a ticket share one binary label indicating whether its committed and intended destinations differ.

A command-line process generated 640 tickets in eight batches of 80. For ticket $i=0,\ldots,639$ the intended destination was $(17i+3)\bmod 11$. Before calling the tool, the generator advanced the submitted destination by one modulo 11 with probabilities
\[
 (.015,.060,.130,.220,.025,.080,.160,.280)
\]
in batches 0 through 7, respectively, using Python's random number generator with seed 2412 in ticket order. A local Model Context Protocol (MCP) client called the \texttt{record} tool once per ticket over standard input and output \citep{mcp_spec}. The Python SDK was version 1.29.0 and the negotiated protocol version was 2025-11-25. After shutdown, a separate read-only SQLite connection retrieved the receipts by ticket identifier.

\begin{figure}[htbp]
\centering
\includegraphics[width=\linewidth]{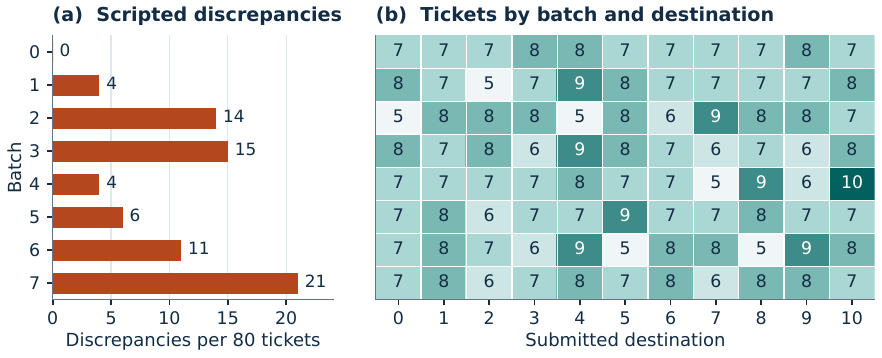}
\caption{A single ledger supports two audit designs. Rows align across panels. Panel (a) gives counts of discrepancies with the intended destination. Panel (b) counts all tickets using fields available before reconciliation. Each row sums to 80.}
\label{fig:mcp}
\end{figure}

All 640 calls returned \texttt{stored} and every receipt matched the submitted value. All 75 discrepancies with intended destinations were scripted (\cref{fig:mcp}). A fresh run reproduced the archived receipts byte for byte. The experiment involved no live model or external service.

We treat the manifest as a reference available at verification time. The full ledger lets us evaluate each design retrospectively. We count distinct ticket checks, holding the 640 calls fixed. Here the check is automatic. In a manual audit it could require consulting a separate case file.

\subsection{Paired batches and a fixed verification budget}
Pair each of batches 0--3 with each of batches 4--7. Each ticket occurs in four of the 16 reports. At 15\%, each report draws 24 of its 160 tickets. Color fills all 384 sample positions with exactly 96 distinct tickets, compared with 109.21 in expectation for PRN and 305.92 for independent draws with caching (\cref{tab:exchange}).

\newpage
At an expected budget of 96, PRN can afford a quota of 20. Even observing zero discrepancies then fails to certify a rate of at most 20\% under the deterministic test in \ref{app:decisions}. At quota 24, zero discrepancies suffice. Of the 16 reports, 14 meet the target in the full ledger. Color certifies 1.77 of these in expectation (\cref{fig:budget-fixed}(c)). At the same quota all methods have the same certification probability for each report.

\subsection{Reports by batch and submitted destination}
An intake team can audit each batch while a routing team audits each submitted destination. Both teams use the fields in \cref{fig:mcp}(b) to define their reports. Each ticket belongs to one batch and one destination. The 11 destination sizes range from 54 to 63. A misrouted ticket remains in the report for its submitted destination. For example, ticket 86 belongs to batch 1 and destination 3 even after verification. For Match, add three temporary batches of size 80 and fill destination deficits in index order with their 240 dummy tickets. Decompose the resulting regular graph into 80 matchings and remove all dummy tickets before drawing ranks.

\begin{table}[htbp]
\centering
\caption{Expected distinct checks at quotas $\lceil f N_j\rceil$. Dest.\ gives the destination quota range and Slots sums all 19 quotas. Ind.\ draws independently and caches labels. Savings compare Match with PRN before rounding.}
\label{tab:mcp}\par\smallskip
\footnotesize
\setlength{\tabcolsep}{3.2pt}
\begin{tabular}{@{}rrrrrrrrrr@{}}
\toprule
$f$ (\%) & Batch & Dest. & Slots & $L_0$ & Ind. & PRN & Greedy & Match & Savings (\%)\\
\midrule
\TicketRows
\bottomrule
\end{tabular}
\end{table}

At 15\%, Match uses 104.90 checks in expectation for 197 sample positions. It saves 7.65\% over PRN and 0.12 checks over Greedy (\cref{tab:mcp}). These costs follow from integration as in \ref{app:replay}. At this fraction the destination quotas alone require 101 distinct tickets. Even an unrestricted coupling could save at most another 3.90 checks on average, up to rounding.

\newpage
\subsection{Limits of the matching construction}
Match minimizes expected cost among legal colorings here. Fix a ticket and restrict attention to its two reports. By exchangeability of color ranks, the probability that either report selects it depends only on the sizes, quotas and number of shared colors. Merging a color exclusive to one report with a color exclusive to the other increases this number by one and weakly reduces the ticket's union probability by \cref{thm:merge} applied to these two reports alone. Thus the largest possible color intersection minimizes that probability. Every batch retains all 80 colors, so every destination's colors are contained in those of every batch. Match realizes the individual minima simultaneously.

\paragraph{Why a more general coupling can improve}
At 5\%, take the coloring in \texttt{mcp\_coloring.csv} and two equally probable color orders beginning with $(33,42,74,27,45,55)$ and $(33,42,55,45,27,74)$, respectively. Append the remaining colors in increasing order. Swap the entire batch 0 sample between these two orders and leave all other samples unchanged. This preserves every report's sample law, while the two costs change from 37 and 39 to 37 and 38. Each complete order has probability $1/80!$. The improvement is negligible in practice, but it proves that the optimum over legal colorings is strictly above the unrestricted optimum. The supplied code verifies this exchange and analogous witnesses at 15\% and 30\%.

\clearpage
\bibliographystyle{elsarticle-num}
\renewcommand{\UrlFont}{\footnotesize\ttfamily}
\bibliography{references}
\end{document}